# Heterogeneous Multi-Robot Air-Ground Collaborative SLAM

Haichuan Li
haichuan.li@evenrobot.com
https://haichuan.evenrobot.com/blog/heterogeneous-cslam/

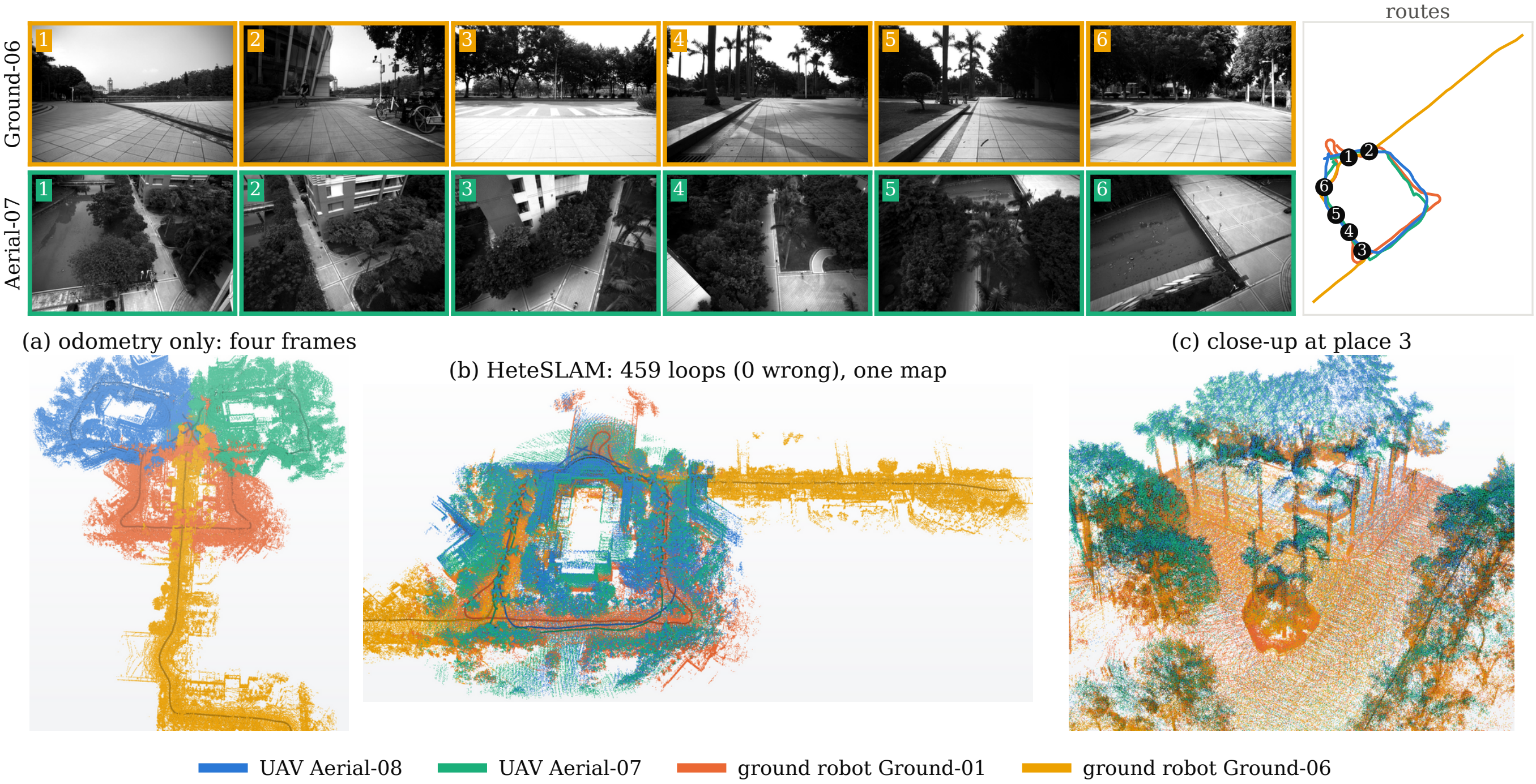

Fig. 1: A heterogeneous team on the campus: two UAVs and two UGVs. Top: camera views of a ground robot and a UAV at six places both visited (for context; HeteSLAM uses LiDAR only), and the four routes. (a) Each robot's LiDAR keyframes with its own odometry: four maps in four frames. (b) HeteSLAM: every robot communicates every other robot's map; 459 inter-robot loops, none wrong, merge the four maps into one (position error 0.13–0.31 m per robot). (c) Close-up of the merged map at place 3: the palm trunks and the plaza seen by the ground robots meet the crowns seen by the UAVs.

***Abstract*—Aerial and ground robots explore scenes from complementary sides: UAVs cover large areas quickly and look over buildings and canopy, while UGVs move under the trees and along the facades. A team that combines them maps large sites faster and more completely than either kind of robot alone, provided that all robots build one global map. Collaborative SLAM merges the robots' maps through inter-robot loop closures, places that different robots recognize as the same. Between UAVs and UGVs this recognition is the hard part, because the same object looks entirely different from the two viewpoints: a tree is a crown from 25 m above and a trunk from the street, a building a roof for one robot and a facade for the other. The robots fail to agree that they have seen the same place, or agree on the wrong one, and a single wrong loop corrupts the shared map. We observe that, although the two views differ almost everywhere, they share the top layer of a scene: wherever a structure rises above the ground, the ground robot sees it from below and the UAV from above. HeteSLAM is a heterogeneous multi-robot collaborative LiDAR SLAM system built on this observation. Each robot runs its own local SLAM; every robot communicates with every other robot and searches its submaps for loops with a training-free detector that describes and verifies places by their top layer, on submaps of both robots, confirmed by the querying robot's neighboring keyframes; and one pose graph merges all robots, without any initial guess of their relative poses. In simulation and in real-world experiments, HeteSLAM finds inter-robot loops between UAVs and ground robots where existing place recognition finds almost none, and merges a team of two UAVs and two ground robots into one consistent map without a single wrong loop.**

## I. Introduction

UAVs and ground robots complement each other. A UAV covers a large area quickly, passes over obstacles and sees roofs, canopy and open ground from above; a ground robot moves under the trees and along the facades, sees what the UAV cannot, and carries heavier sensors and payloads. Together they can map a campus, a park or a disaster site faster and more completely than either kind of robot alone, but only if they act on one shared map. Collaborative SLAM builds that map from each robot's own odometry and inter-robot loop closures, the moments at which a robot recognizes a place that another robot has mapped [7]. For LiDAR, such place recognition works well between robots that share a viewpoint [5, 6, 13, 4, 10].

Between a UAV and a ground robot, it breaks down for four reasons. First, the same object looks entirely different from the two viewpoints: a tree is a crown from above and a trunk from the street, a building a roof for one robot and a facade for the other, so the two robots' descriptions of one place have little in common and they fail to agree that they have been there (Fig. 1, top). Second, the views overlap only partly: a UAV's LiDAR, tilted to see the ground, covers a sector of each place, while a ground robot sees little beyond the first row of structure. Third, the robots share no common reference: the ground under a canopy is invisible from above, a UAV's height above it must be estimated, and the robots' relative pose is unknown. Fourth, a mistake is costly: one wrong loop, an agreement on the wrong place, distorts the merged map for every robot of the team. Without reliable inter-robot loops, the team map falls apart into one map per robot (Fig. 1a).

We address these difficulties with three hypotheses. **H1:** although a UAV and a UGV see different parts of every object, they share its footprint: the bird's-eye-view (BEV) cells occupied by structure that rises above the ground, the *top layer* of the scene. **H2:** describing and verifying places by their top layer alone lets robots recognize each other's places across the viewpoint gap, without training and without an initial guess of their relative pose. **H3:** with every robot searching every other robot's map and one robust pose graph, a team of UAVs and UGVs merges into one consistent map without wrong loops. Section III tests H1 on real data, Section IV turns H1 into HeteSLAM, and Section V gives first evidence for H2 and H3 in simulation and on the GrAco dataset [17]. Contributions:

- the top-layer principle for air-ground LiDAR loop closure, with a measurement of what UAVs and UGVs share per height layer on five real air-ground pairs;
- HeteSLAM, a heterogeneous multi-robot collaborative LiDAR SLAM system: local SLAM with a UAV height-above-ground estimate, a training-free top-layer loop detector with sequence consensus, and a team pose graph that needs no initial relative pose;
- Test in simulation and on real data: inter-robot loop recall on air-ground pairs against eight baselines on identical input, and a global map of two UAVs and two UGVs.

## II. Related Work

**Multi-robot collaborative SLAM.** Collaborative SLAM systems merge the maps of several robots through inter-robot loop closures, centralized or distributed [8, 11, 3, 16, 7]. They assume robots that perceive a place alike, typically ground robots with similar sensors. HeteSLAM keeps their structure and makes the front end work across UAVs and UGVs.

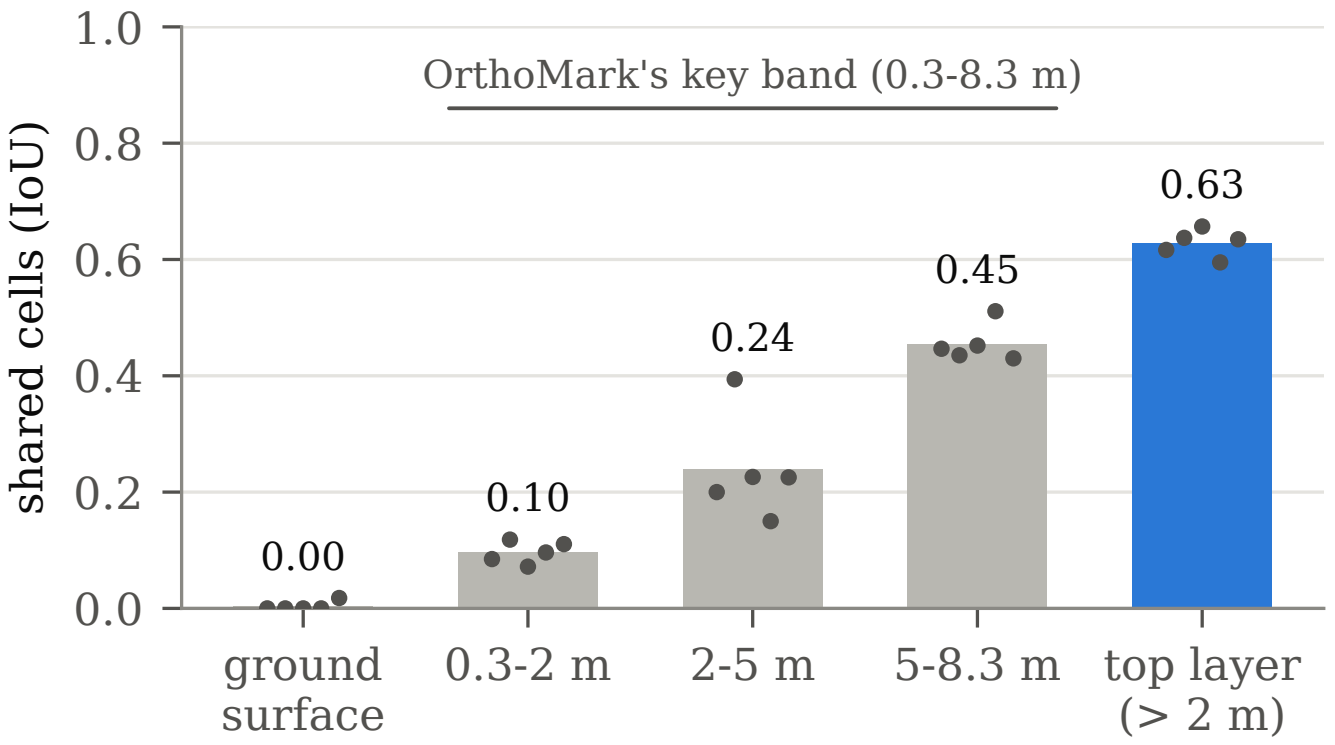

Fig. 2: Bird's-eye-view cells occupied in both a UAV's and a ground robot's cloud (IoU, 0.5 m cells, co-located keyframes) per height layer above the terrain. Bars: mean over five GrAco air-ground pairs; dots: individual pairs. The top layer, a cell occupied anywhere above 2 m, is shared most.

**LiDAR place recognition.** Handcrafted descriptors summarize a scan in polar or BEV form [5, 6, 4], RING++ [13] adds roto-translation invariance, BEVPlace++ [10] learns BEV features, and OrthoMark [9] registers orthographic height layers. They are designed for sensors near the ground and describe the structure such a sensor sees.

**Aerial-ground localization.** Cross-source place recognition matches ground scans to a prior aerial map with learned descriptors [2, 1]. Between robots that explore together, ATCM [14] corrects the viewpoint in the height domain of a scan descriptor. HeteSLAM describes places by the layer both robots observe and needs neither training nor a prior map.

## III. What do UAVs and ground robots both see?

What a LiDAR sees depends on where it is: from the ground, the lower and lateral surfaces of the surrounding objects; from above, their upper surfaces. A UAV and a UGV therefore observe different parts of the same object, the crown and the trunk of a tree, the roof and the facade of a building, and descriptions of what each sees disagree. What both observe is that the object stands there: structure rising above the ground occupies the same BEV cells, whichever part of it each robot sees. The ground surface, often occluded for one of the two, and low clutter, mostly hidden from above, are rarely shared. We call the BEV cells that contain structure above a height $h_0$, which separates clutter from structure, the *top layer*. On five real air-ground pairs, covering three flights at 20 and 25 m and three ground routes, we measure per height layer the intersection over union of the BEV cells that both robots occupy around co-located keyframes (Fig. 2). Sharing is lowest for the ground surface, grows with height and is highest for the top layer, in every pair, which supports H1. Descriptors built for ground robots, such as OrthoMark's key [9], emphasize the lower layers, where the two views differ; Fig. 3 shows two robots' top layers meeting.

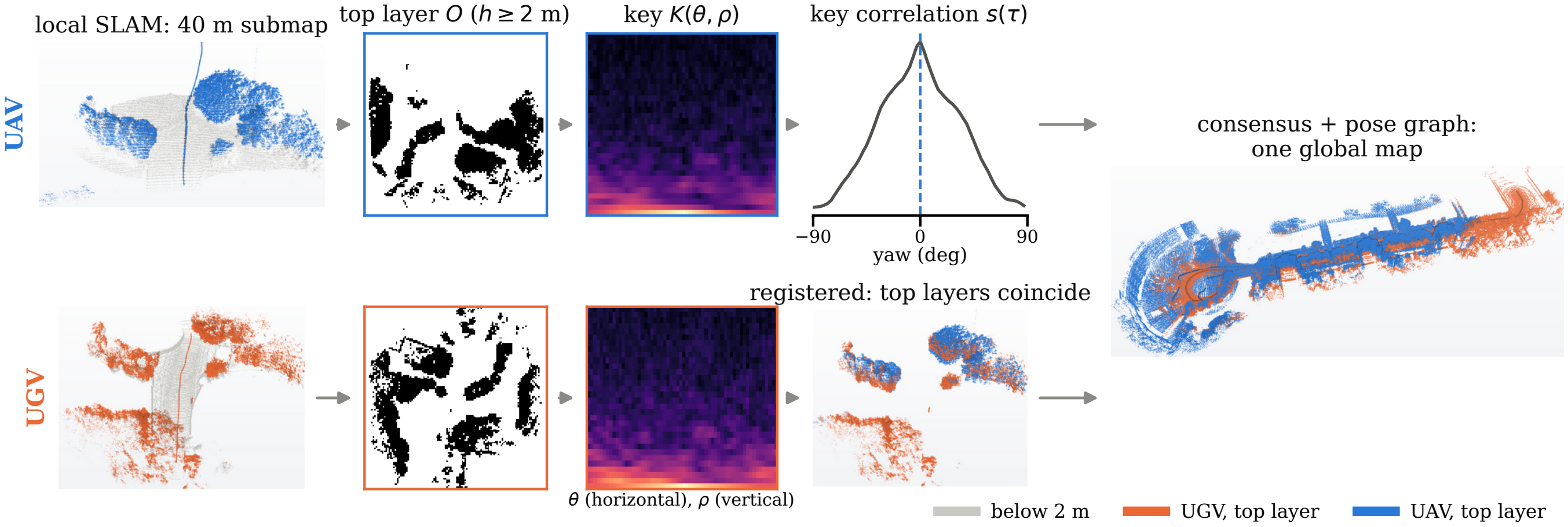

Fig. 3: HeteSLAM at a road crossing under trees shared by a UAV (top) and a UGV (bottom). Each robot runs local SLAM and builds a submap; the UGV sees trunks and the undersides of the canopy, the UAV the crowns from above (points less than 2 m above the terrain in gray). Each top layer $O$ is turned into a key $K$, the polar magnitude of $O$'s Fourier transform, which is invariant to translation. Correlating the two keys gives a peaked score and the relative yaw; after registration the two top layers coincide. Consensus accepts the loop, and one pose graph merges the robots' maps into one global map.

## IV. HETESLAM

HeteSLAM rests on three design choices that set it apart from collaborative SLAM for homogeneous teams. *(i) Describe what both robots see.* Instead of adapting a ground-robot descriptor to the aerial view, every place is described and verified by its top layer only (Section III), which is invariant to the viewpoint by construction; one detector therefore serves every pair of robots, UAV–UGV, UAV–UAV and UGV–UGV, without training. *(ii) Give both robots the same reference.* A UAV estimates its own height above ground, and both robots describe places by submaps that cover similar extents of space, so that their top layers are comparable. *(iii) Let time decide.* A loop is accepted only when the querying robot's neighboring keyframes agree on it, and the team pose graph initializes every robot's frame from mutually consistent loops, so the team needs no initial guess and tolerates wrong matches. Fig. 3 shows the pipeline on real data.

### *A. Problem formulation*

A team $\mathcal{R}$ of UAVs and UGVs explores one area. Robot $r$ estimates keyframe poses $O_k^r$ in its own odometry frame. Since each robot's clouds are leveled by its odometry, two robots' frames differ by a rotation about the vertical and a translation, and an inter-robot loop between keyframe $q$ of robot $r'$ and keyframe $d$ of robot $r$ is a relative pose $T \in SE(2)$, heights being handled by the normalization below. The goal is the set of correct loops and, from them, the transforms $G_{rr'}$ that place all robots in one frame.

### *B. Local SLAM and height above ground*

Each robot runs LiDAR-inertial odometry (a FAST-LIO2-style filter [12] with gravity re-leveling) and keeps a keyframe every metre. A UGV knows its sensor height $m$. A UAV estimates its height above ground at keyframe $k$ as its odometry height $z_k$ corrected by its own ground observations,

$$a_k = z_k + \underset{j \in \mathcal{C}_k}{\mathrm{median}} \, (\hat{a}_j - z_j), \tag{1}$$

where $\hat{a}_j$ is the sensor's height above a plane fitted by RANSAC to the lowest returns of keyframe $j$, and $\mathcal{C}_k$ holds the five most recent keyframes $j < k$ whose plane is confident (at least 300 inliers in 20 cells of 2 m, residual below 0.12 m, tilt below $10^\circ$). Following the most recent planes, the correction tracks the drift of the odometry's height, while canopy and roofs, which fail the confidence test, do not corrupt it.

### *C. Submaps*

A UAV's tilted LiDAR covers a sector of each place, and a UGV sees little beyond the first row of structure. Robot $r$ therefore describes keyframe $k$ by the submap

$$\mathcal{S}_k^r = \bigcup_{j:\, |s_j - s_k| \leq L/2} (O_k^r)^{-1} \, O_j^r \, \mathcal{P}_j, \tag{2}$$

the clouds $\mathcal{P}_j$ of its own keyframes within $L = 40\,\mathrm{m}$ of travel $s$, stitched with its own odometry (0.2 m voxels, 1–80 m range). A UAV's submap is stitched in the sensor frame and shifted once by $m - a_k$: shifting each keyframe before stitching would apply every altitude change inside the submap twice.

### *D. Top layer*

For a return $p_i$ in BEV cell $c_i$ (2 m cells), the local ground is the lowest return of the cell's $3 \times 3$ neighborhood, capped for UAVs, which see no ground under canopy, at 1 m above the submap's ground level $\bar{g}$:

$$g(c) = \min\Big( \min_{j:\, c_j \in \mathcal{N}(c)} z_j, \; \bar{g} + 1\,\mathrm{m} \Big), \qquad h_i = z_i - g(c_i). \tag{3}$$

The top layer is $\mathcal{T}(\mathcal{S}) = \{p_i \in \mathcal{S} : h_i \geq h_0\}$ with $h_0 = 2\,\mathrm{m}$.

### *E. Top-layer key*

Two robots' submaps differ by an unknown rotation and translation. We rasterize the top layer into a binary image $O(u)$ (1 m cells, $128 \times 128$, tapered to zero between 49 and 60 m) and use the magnitude of its Fourier transform, which a translation $t$ leaves unchanged,

$$|\mathcal{F}\{O(\cdot - t)\}(\omega)| = \left| e^{-i2\pi\langle\omega,t\rangle} \mathcal{F}\{O\}(\omega) \right| = |\mathcal{F}\{O\}(\omega)|\,. \tag{4}$$

In polar coordinates, $K(\theta, \rho) = \sqrt{|\mathcal{F}\{O\}|(\rho\cos\theta, \rho\sin\theta)}$ with $N_\theta = 60$ angles in $[0, \pi)$ and $N_\rho = 32$ radial frequencies, standardized to zero mean and unit variance, a rotation by $\psi$ becomes the circular shift $K(\theta - \psi, \rho)$. Two keys are therefore compared by

$$s(q, d) = \max_\tau \frac{1}{N_\theta N_\rho} \sum_{\theta,\rho} K_q(\theta, \rho)\, K_d(\theta + \tau, \rho), \tag{5}$$

computed with FFTs along $\theta$, which also yields the relative yaw up to $\pi$. Each query retrieves the 50 submaps of the other robot with the highest $s$.

### *F. Verification*

Each candidate is tested under six yaw hypotheses: the three best peaks $\tau_1, \tau_2, \tau_3$ of the key correlation, each also turned by $\pi$, since two robots may see a structure from opposite sides. For hypothesis $\psi$, the translation is found by phase correlation of BEV occupancy layers $l$ (0.5 m cells, heights 0.3–1.3, 1.3–3 and 3–8.3 m), the candidate rotated by $\psi$:

$$t^* = \arg\max_t \; \mathcal{F}^{-1} \left[ \frac{\sum_l F_{q,l}\, F^*_{d,l}}{\left| \sum_l F_{q,l}\, F^*_{d,l} \right|} \right] (t). \tag{6}$$

The registered pair is then scored on the top layer alone. Every 0.5 m cell $c$ carries a column of 16 bits, $b_n(c) = 1$ if some return of the cell lies at a height $h \in [h_0 + n\Delta h, h_0 + (n + 1)\Delta h)$, $\Delta h = 0.5$ m, and the two submaps must agree in both directions within their overlapping 35 m disks:

$$A = \min\left( \frac{\sum_c |b_q(c) \wedge Db_d(c)|}{\sum_c |b_q(c)|},\; \frac{\sum_c |b_d(c) \wedge Db_q(c)|}{\sum_c |b_d(c)|} \right), \tag{7}$$

$D$ dilating a column over its $3 \times 3$ neighborhood. The score $\sigma = A \cdot s$ of the best hypothesis ranks the candidate, and its $(\psi, t^*)$ gives the relative pose $T$. The two-sided agreement rejects a candidate whose top layer merely contains, or is contained in, the query's.

### *G. Consensus*

A verified candidate $a$ places the query sensor in the database robot's frame, $X_a = P_{d_a} T_a^{-1}$, with $P_{d_a}$ the candidate's keyframe pose. Within one query, the candidate whose placement agrees with the most score of the others is kept,

$$a^* = \arg\max_a \sum_b \sigma_b \nVdash [X_a \approx X_b]\,, \tag{8}$$

where $\approx$ means within 3 m and 6°. Across queries, the querying robot's own odometry carries the candidates of its $\pm 5$ neighboring keyframes $q'$ to the query, $X_b\,(O_{q'})^{-1}\,O_q$, and the candidate with the largest agreeing support over this window wins. Its relative pose becomes the support-weighted mean of the agreeing placements, which is less noisy than any single registration. A loop is reported 5 keyframes after query.

TABLE I: The team of Fig. 1, two UAVs (A07, A08) and two UGVs (G01, G06), each with its own odometry. Per robot pair: loop recall in both query directions, and the error of the merged map where the two robots' trajectories meet (median relative-pose error of keyframes within 5 m).

| Robot pair | | Loop recall | Error where maps meet |
| --- | --- | --- | --- |
| A08–G01 | UAV–UGV | 0.93 / 1.00 | 0.37 m |
| A08–G06 | UAV–UGV | 1.00 / 0.99 | 0.24 m |
| A07–G01 | UAV–UGV | 0.96 / 0.94 | 0.32 m |
| A07–G06 | UAV–UGV | 1.00 / 0.94 | 0.15 m |
| A07–A08 | UAV–UAV | 0.94 / 0.99 | 0.22 m |
| G01–G06 | UGV–UGV | 1.00 / 1.00 | 0.30 m |
| Team: 459 loops in the pose graph, 0 wrong; position error (RMSE) A07 0.13 m, A08 0.26 m, G01 0.31 m, G06 0.30 m | | | |

### *H. Team pose graph*

A loop between query keyframe $q$ of robot $r'$ and keyframe $d$ of robot $r$ implies the frame transform $G_{rr'} = O_d^r\, T\, (O_q^{r'})^{-1}$. For each robot pair, the largest cluster of mutually consistent transforms (5 m, 5°, at least five loops) initializes $G_{rr'}$, and the frames are chained from a reference robot along a spanning tree of the team; no initial guess is needed. One SE(2) pose graph over all robots then minimizes

$$\sum_{\text{odometry}} \|e_{ij}\|^2_{\Sigma_o} + \sum_{\text{loops}} \rho_c\left(\|e_{ij}\|^2_{\Sigma_l}\right), \qquad \rho_c(x) = c^2 \log\left(1 + x/c^2\right), \tag{9}$$

with a Cauchy kernel whose scale $c$ is decreased from 10 to 1 m; between the stages, loops with a residual above 3 m or 6° are set aside and re-admitted when they fit again. Heights come from each robot's odometry.

## V. EXPERIMENTS

**Setup.** We evaluate in simulation and on GrAco [17], which records UAVs and UGVs on one campus, each with a VLP-16 LiDAR and RTK/INS reference poses; on the UAVs the LiDAR's spin axis points 45° below the horizon, and flights are 20–40 m above take-off. Every keyframe of each robot queries all keyframes of every other robot; a query is closable if the other robot passed within 10 m, and loop recall is the share of closable queries whose top-1 match has a relative pose within 2 m and 5° of the reference. For the loop detector, all methods receive the same input, both robots' 40 m submaps stitched with reference poses, and each baseline is also run with our sequence consensus, the better result being reported. We compare Scan Context++ [6], Contour Context [4], RING++ [13], BEVPlace++ [10], the Swarm-SLAM front end [7] (Scan Context with TEASER++ [15], SC+TEASER), OrthoMark [9], and ATCM [14], which we re-implemented; CGLD is ATCM's descriptor.

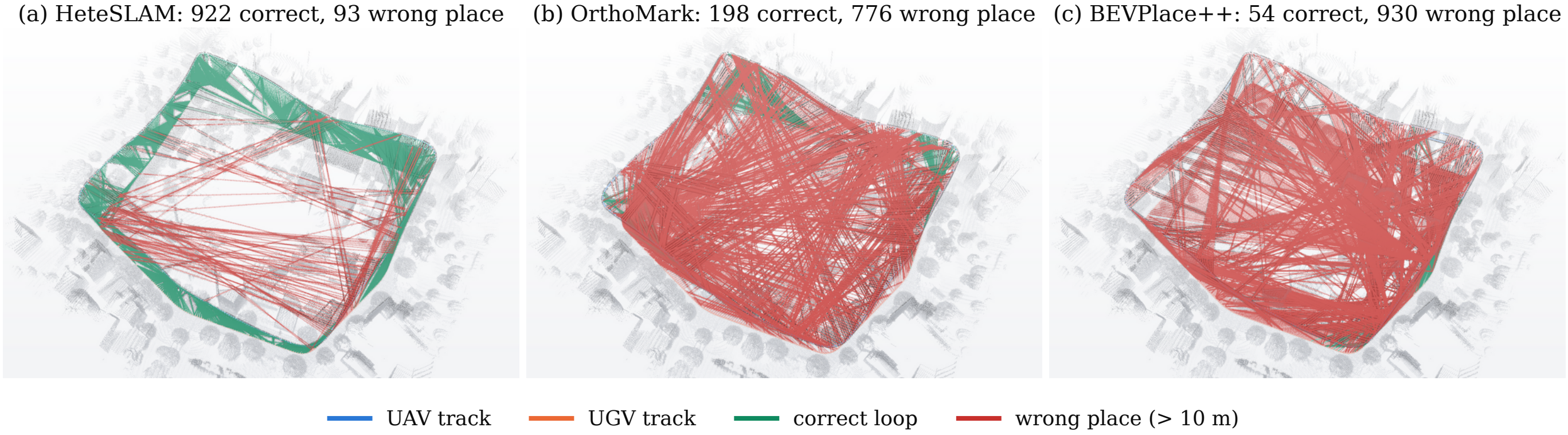

Fig. 4: Simulation: a city with low vegetation and tree-lined streets, a UGV and a UAV 25 m above it. The top-1 match of every closable query on the same submaps: correct loops (green) and wrong places (red).

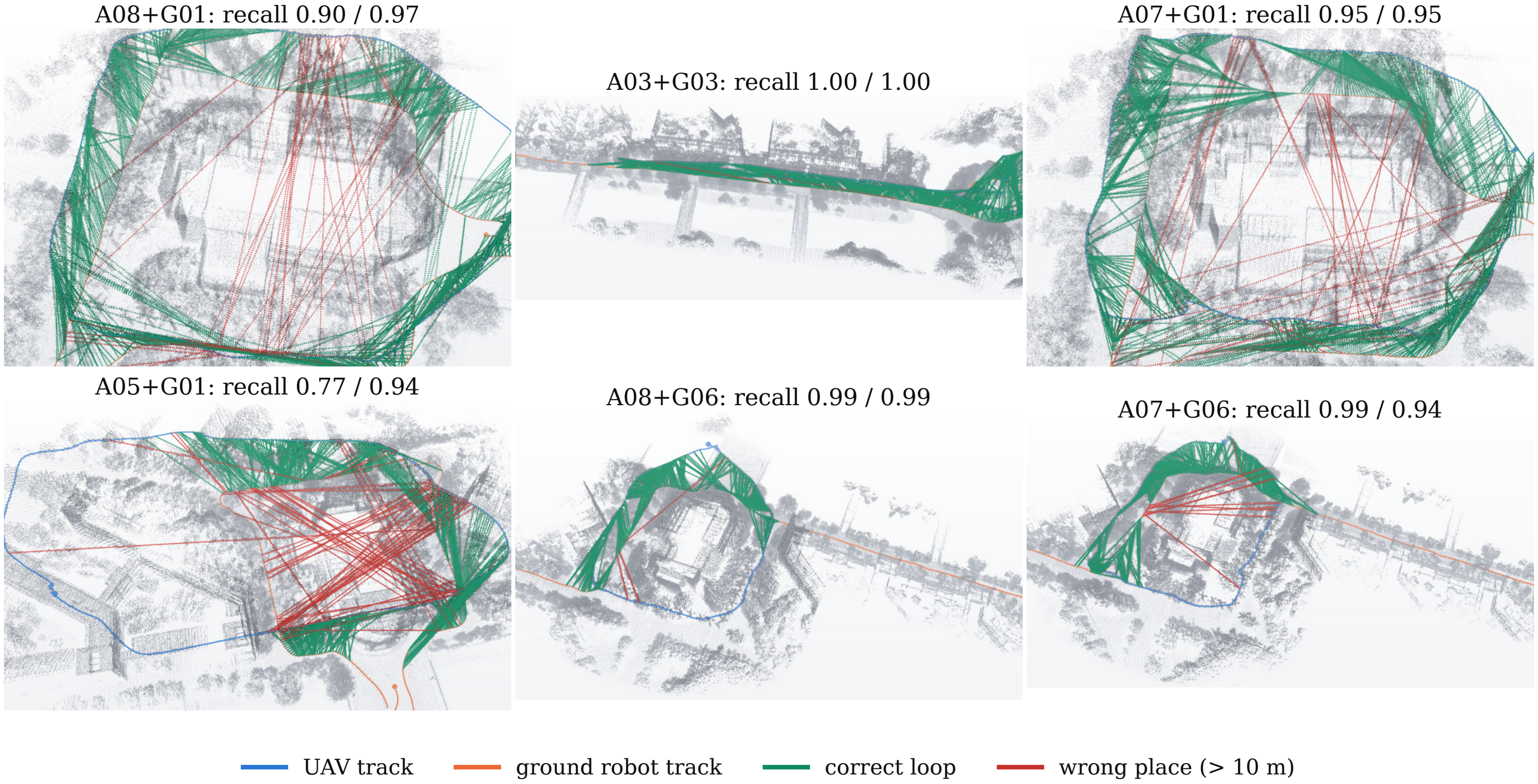

Fig. 5: HeteSLAM's loops on six GrAco air-ground pairs: the top-1 match of every closable query, with the loop recall.

TABLE II: Simulation: Loop recall UAV→UGV / UGV→UAV on the same submaps.

| Method | Loop recall |
| --- | --- |
| Scan Context++ [6] | 0.00 / 0.00 |
| Contour Context [4] | 0.00 / 0.00 |
| ATCM [14] | 0.00 / 0.00 |
| CGLD (ATCM's descriptor) | 0.14 / 0.11 |
| RING++ [13] | 0.02 / 0.00 |
| BEVPlace++ [10] | 0.03 / 0.08 |
| OrthoMark [9] | 0.14 / 0.25 |
| HeteSLAM | **0.90 / 0.92** |

**Multi-robot team.** Table I and Fig. 1 show the full system on two UAVs and two UGVs, each with its own odometry. All six robot pairs find each other, the four UAV–UGV pairs, the two UAVs and the two UGVs, with loop recall 0.93–1.00 in every direction. The pose graph merges the four maps with 459 inter-robot loops, none of them wrong; each robot's position error stays at the level of its own odometry (0.13–0.31 m), and wherever two robots' trajectories meet, the merged maps agree to 0.15–0.37 m. These results support H3. A loop query takes about 0.2 s with 6–10 threads on a Jetson AGX Orin.

## VI. CONCLUSION

Across the viewpoint gap between UAVs and UGVs, what two perspectives of a place share is its top layer. HeteSLAM builds a heterogeneous multi-robot SLAM system on that principle: with one training-free detector, UAVs and UGVs find each other's places in every combination, and a team of two UAVs and two UGVs merges into one map without a single wrong loop. For the final paper we will run HeteSLAM on more teams of UAVs and UGVs, with submaps shared and loops found as the robots move, and measure communication and computation per robot; extend the evaluation to larger teams and larger altitude gaps, including 40 m flights.